\documentclass[11pt]{article}
\usepackage[utf8]{inputenc}
\usepackage[T1]{fontenc}
\usepackage{lmodern}
\usepackage[margin=1in]{geometry}
\usepackage{microtype}
\usepackage{amsmath,amssymb}
\usepackage{booktabs}
\usepackage{float}  % [H]: tables stay where the text introduces them, never in mid-sentence
\usepackage[font=small,labelfont=bf,skip=6pt]{caption}
\usepackage[round]{natbib}

\usepackage{xcolor}
\usepackage{textcomp}
\usepackage{listings}
\usepackage[colorlinks,linkcolor=blue!50!black,citecolor=blue!50!black,urlcolor=blue!50!black]{hyperref}
\hypersetup{pdftitle={Small Hyperbolic Blocks, Direction-and-Magnitude Optimization, and Brier Scores for Embedding Hierarchies},pdfauthor={Bram Cohen}}

\title{Small Hyperbolic Blocks, Direction-and-Magnitude Optimization,\\and Brier Scores for Embedding Hierarchies}
\author{Bram Cohen\\\texttt{bram@bramcohen.com}}
\date{19 December 2026}

\begin{document}
\maketitle

\begin{abstract}

Hyperbolic space, a non-Euclidean geometry in which volume grows exponentially with distance, has become the
standard setting for embedding hierarchies such as taxonomies and lexical databases. We explore how far this
idea can be pushed by changing how hyperbolic embeddings are built and trained, rather than by adding model
complexity. Three changes do most of the work. First, instead of placing each item in a single hyperbolic space,
we split its vector into many small hyperbolic spaces of four or five dimensions each, which does far better
than one large space with the same number of parameters. Second, we train the direction and the magnitude of
each small space separately, since the two play very different roles in hyperbolic space. Third, we train the
model's probabilities on their Brier score in place of the usual log loss, which cuts the remaining error roughly in half
at small sizes and is not specific to geometry. On standard WordNet benchmarks these
methods give material improvements over the best published results at the same number of parameters per item:
at ten numbers per noun, for example, the average rank of a noun's true ancestors falls from 1.46
to 1.05. We release complete code for the main
results.

\end{abstract}

\section{Introduction}

Many kinds of data are hierarchical: taxonomies, ontologies, file systems, the ``is a'' relations of a
lexicon. A hierarchy has a branching structure that grows exponentially with depth, and ordinary Euclidean
space grows only polynomially. A tree therefore cannot be placed in low-dimensional Euclidean space without
either crowding its leaves together or stretching its distances. Hyperbolic space grows exponentially, and any
tree can be embedded in the hyperbolic plane with arbitrarily low distortion \citep{sarkar2011}.
\citet{krioukov2010} argued that hyperbolic geometry underlies many complex networks. \citet{nickel2017}
turned this into a learning method: they trained embeddings of the WordNet noun hierarchy \citep{miller1995}
in the Poincaré ball and showed that five hyperbolic dimensions did better than two hundred Euclidean ones on
their benchmark.

A line of work followed. \citet{nickel2018} moved to the Lorentz model of hyperbolic space for more stable
optimization. \citet{law2019} trained on a squared Lorentzian distance and reported the best ten-dimensional
result on WordNet reconstruction we are aware of. \citet{sala2018} studied the trade-off between dimension and
numerical precision. \citet{yu2019,yu2021} proposed tiling-based and multi-component representations that keep
hyperbolic points accurate at large radii. \citet{gu2019} learned products of hyperbolic, spherical and
Euclidean factors, and found that several small hyperbolic factors could beat one large one on tree-like
graphs. Hyperbolic geometry has also entered neural networks \citep{ganea2018nn}, graph neural networks
\citep{chami2019}, knowledge graph embedding \citep{chami2020} and word embeddings
\citep{tifrea2019,dhingra2018}.

A second line of work encodes a partial order directly, so that ``A is a B'' becomes containment of regions
rather than closeness of points. Order embeddings \citep{vendrov2016} use the reversed product order on the
positive orthant. Hyperbolic entailment cones \citep{ganea2018cones} attach a cone to each point of hyperbolic
space. Disk embeddings \citep{suzuki2019} use balls. Box embeddings \citep{vilnis2018,patel2020,dasgupta2020}
use axis-aligned boxes. Density order embeddings \citep{athiwaratkun2018} use Gaussians. Shadow Cones
\citep{yu2024} generalize cones through the shadows cast by a light source. These methods are compared on a
common split of WordNet released by \citet{ganea2018cones}.

Two observations motivated this work. The first is about optimization. A point of hyperbolic space has a
direction and a distance from the centre, and the two play very different roles: moving outward makes a point
more specific, while turning moves it among its peers. The published trainers update all coordinates of a
point together, either by Riemannian gradient descent \citep{bonnabel2013,becigneul2019} or by Adam
\citep{kingma2015} on the raw coordinates. In Euclidean space many independent coordinate updates still add up
to the right thing. In hyperbolic space the coordinates interact through the length, so there is reason to
treat direction and length separately. The idea of separating a vector's direction from its length during
training is familiar from weight normalization \citep{salimans2016}, ND-Adam \citep{zhang2017} and recent work
on decoupled updates for network weights \citep{hagele2026}. We apply it to embeddings stored as plain
vectors, without storing the direction and length separately.

The second is about dimension. A single hyperbolic space of high dimension behaves increasingly like a
Euclidean one on the scale of typical distances. Published results show this: on WordNet reconstruction the
Poincaré model gains almost nothing from 10 to 200 dimensions \citep{nickel2017,bansal2021}. If the benefit of
hyperbolic geometry is concentrated in few dimensions, a long vector may do better as many small hyperbolic
spaces than as one large one. \citet{gu2019} found this with products of small factors on graphs of a few
thousand nodes. We test it at the scale of all 82,115 WordNet nouns and find the best block size is about
four.

The third change is not about geometry at all. Embedding models of this kind turn distances into probabilities over
candidate answers, and are trained on the log of the probability given to the right one. We train on the Brier score
\citep{brier1950} of the same probabilities. Squared error has been used to train classifiers before
\citep{lakshminarayanan2017,hui2021}, but we know of no earlier use for embeddings of hierarchies or for this kind of
ranking loss.

Our contributions are: (i) a representation of hyperbolic embeddings as plain vectors cut into small
hyperbolic blocks, with an optimizer that runs Adam separately on each block's direction and length; (ii) a
Brier-score version of the standard ranking objective, which on reconstruction roughly halves the remaining error at 5
and 10 numbers per noun; (iii) results on WordNet reconstruction that are ahead
of every published number we found at 5, 10, 20 and 50 numbers per noun; (iv) a ball-containment model with a
probability loss that is ahead of the best published methods on the yes/no entailment benchmark at 5 and 10
numbers per noun and at every fraction of training data; (v) complete code for the main results, checked
bit for bit against our original experiment code.

\section{Method}

\subsection{Hyperbolic blocks}

A noun is a vector of $D$ real numbers, stored and updated as an ordinary tensor. We cut it into consecutive
blocks of $k$ numbers. For a block $x$ we write $r = |x|$ for its length and $u = x/|x|$ for its direction. We
read the block as the point of hyperbolic $k$-space whose distance from a fixed centre is $r$ and whose
direction from that centre is $u$. Polar coordinates in hyperbolic space give the distance between two such
points, with lengths $r_1, r_2$ and angle $\theta$ between their directions, through the hyperbolic law of
cosines:

\begin{equation*}
  \cosh d = \cosh r_1 \cosh r_2 - \sinh r_1 \sinh r_2 \cos\theta.
\end{equation*}

The distance between two nouns is the square root of the sum over blocks of $d^2$. This is the distance of the
product of $D/k$ hyperbolic $k$-spaces, the construction of \citet{gu2019}, with every factor of curvature
$-1$ and no Euclidean or spherical factors. We compute $\cos\theta$ from the dot product of the two blocks
divided by their lengths, so no angle is ever stored. Two details matter numerically. The function
$\operatorname{arcosh}$ has an infinite derivative at 1, where coincident points sit, so we compute
$\operatorname{arcosh}(1+x)^2$ as $2x$ for $x$ below $10^{-6}$ and keep the unused branch away from the
singularity. Lengths are clamped away from zero before dividing. Both changes alter only the gradient on lanes
whose value is discarded.

When $D$ is not a multiple of $k$ we mix block sizes. For 50 numbers we use ten blocks of 4 and two of 5. For
5 and 10 we use one and two blocks of 5.

\subsection{Direction-and-magnitude Adam}
\label{sec:adam}

Each step, the optimizer reads every block $x$ as a length $r$ and a direction $u$, and splits the gradient
$g$ the same way. The length gets the radial component $g\cdot u$. The direction gets the tangential
component, scaled as if the direction were stored as a vector of length $1/\pi$, that is $(g - (g\cdot u)u)\,
r\pi$. Two Adam optimizers with the usual settings ($\beta_1 = 0.9$, $\beta_2 = 0.999$, $\epsilon = 10^{-8}$,
bias correction) run on these two parts separately. The direction is moved by its Adam step and renormalized,
the length by its own, and the block is written back as $r'u'$. If a length step would go below zero, the
length is mirrored and its first moment changes sign, so that the point passes through the centre. The model
stores only the plain vector; the four moment tensors are optimizer state. A copy of the same model that
stores the direction and length in separate lanes and trains them with Adam follows the same trajectory to
rounding error, which is how we checked this optimizer.

The effect is that every block's direction and length get their own adaptive step sizes. We expected this to
matter because, in the stored coordinates, the two parts of the gradient have very different sizes once points
move away from the centre. For two random points of a 4-dimensional block at equal length $r$, the radial part
of the gradient of their distance is close to 1 at every length we measured, while the tangential part falls
roughly like $1/r$: medians 0.69, 0.47, 0.20 and 0.11 at $r = 0.5$, 2, 5 and 9. In our trained ten-number
models the block lengths have median 10 (10th to 90th percentile 6.5 to 15). We suspected that a shared
per-coordinate step size, as in plain Adam, would serve one of the two parts poorly. We have not tested
directly whether this is why the optimizer helps.

\subsection{Ranking loss and its Brier version}

We use the training setup of \citet{nickel2017} for reconstruction. For each (noun, ancestor) pair, 50 wrong
answers are drawn uniformly from the nouns that are not ancestors of the noun. The probability of each
candidate is the softmax of minus its distance from the noun. The published loss is the negative log
probability of the true ancestor. We instead score the same probabilities with the Brier score
\citep{brier1950}: the squared error between the probability vector and the one-hot truth.

Our reason for trying this has nothing to do with geometry. A prediction or a guess should be stated as a probability,
and probabilities should be judged by their Brier score. This is how human forecasters are scored in forecasting
tournaments \citep{tetlock2015}, and we see no reason to hold a model to a lower one. Both losses are proper scoring rules
\citep{gneiting2007}, so both reward honest probabilities. They differ in emphasis: the Brier score is bounded, and
pulls hardest on close calls, while the log loss pulls hardest on the worst mistakes.

\subsection{Ball containment for entailment}
\label{sec:balls}

For the yes/no entailment benchmark we use a different representation, found by experiment to do better than
the cone constructions we tried, including hyperbolic ones. A noun is a point $x$ in ordinary Euclidean space
($D-1$ numbers) plus a width $w$ (one number). The noun $v$ is judged a kind of $u$ when $v$'s ball lies
inside $u$'s:

\begin{equation*}
  \lvert x_u - x_v \rvert \le w_u - w_v.
\end{equation*}

Containment of balls is transitive, so the model respects transitivity of ``is a'' by construction. This is
the disk embedding of \citet{suzuki2019} in its Euclidean form, without a hyperbolic metric. We define the
excess $E(u, v) = |x_u - x_v| - (w_u - w_v)$, which is negative exactly when $v$ is inside $u$.

Training follows the benchmark's own construction of wrong pairs. Each true (parent, child) pair comes with
ten wrong pairs. In five the child is replaced by a random noun not below the parent, and in five the parent
is replaced by a random noun not above the child. Each pair gets the probability $p = 1/(1+\exp(E/T))$ with $T
= 0.01$, and the loss is the log loss against the truth. We also tried
the Brier score here and got inferior results: a test F1 of 91.6 at best, against 98.6 with the log loss on the same
seed.

\paragraph{The leave-out rule.} Some of these ``wrong'' pairs are in fact true. Suppose the true pair is ``a dog is an
animal'' and the random replacement for the child is \emph{sparrow}. The result, ``a sparrow is an animal'', is true, but
if it is one of the indirect pairs missing from the training file, nothing tells us so, and it is labelled wrong. With
half the indirect pairs shown, about 8\% of the pairs made by replacing the child are true pairs of this kind.
Replacing the parent almost never produces one.

The probability loss would train the model to reject these pairs, which are exactly the kind it is tested on. We
therefore add one rule: if the child was replaced, and the model already gives the resulting pair a probability above one
half, that pair is left out of the loss for that step. The model has often worked out such a pair correctly from the
direct links, since it knows that a sparrow is a bird and a bird is an animal, and the balls nest. The rule uses only the
model's own current prediction, never the held-out pairs. Its cost is that some real mistakes also go uncorrected. The
margin loss of \citet{ganea2018cones} needs no such rule, because it already ignores any wrong pair that lies inside
the cone.

\paragraph{Schedule.} Training starts with all points near the origin, runs 2,275 steps of Adam at a high constant rate (0.01) and
then 22,750 steps of cosine decay from 0.003. We call the first phase the hot start; on validation it helps
except when no indirect pairs are shown.

\paragraph{What made the difference.} The ball model itself is not new. \citet{suzuki2019} report a test F1 of 72.0
for the Euclidean version at ten dimensions with half the indirect pairs shown, far behind the hyperbolic methods.
Trained our way it reaches 98.7, ahead of all of them. Three changes produce this:
(i) \emph{Basic training.} Adam, batches of 16,384 true pairs and cosine decay take the model to 98.3 with the
margin loss of \citet{ganea2018cones}. This is the largest gain. We have not separated its parts.
(ii) \emph{The probability loss with the leave-out rule.} With half the indirect pairs shown it adds 0.2 points, and
the less is shown the more it adds: 1.9 points at 10\% and 19 at 0\%. The leave-out rule is essential: without it, the
same loss on the same seed gives 95.8 in place of 98.6.
(iii) \emph{The hot start.} It adds about 0.2 points on the same seed.
The blocks and the direction-and-magnitude optimizer of the previous sections are not used here.

\section{Experimental setup}
\label{sec:setup}

\paragraph{WordNet reconstruction.} We use all 82,115 nouns of WordNet 3.0. We build every (noun, ancestor)
pair through hypernym and instance links with the logic of the released Poincaré-embedding code, which gives
743,086 pairs (the 2017 paper reports 743,241, the 2018 paper 769,130). Training and evaluation use the same
pairs, as in the published protocol, so this measures how faithfully a given number of parameters stores the
hierarchy. For each noun its true ancestors are ranked among all nouns by distance, with its other ancestors
removed. Mean rank is one plus the number of non-ancestors ranked ahead, averaged over pairs (lower is
better). MAP is the average precision of the ranking, averaged over nouns (higher is better). We train with
batches of 16,384 pairs for 68,000 steps, i.e. 1,500 passes over the pairs, the budget of the published runs.
The learning rate follows a cosine decay to 1\% of its starting value. The starting rate is chosen from
$\{0.001, 0.003, 0.01, 0.03\}$ per size. Initial directions are uniform and initial block lengths are drawn
from $N(2, 0.6^2)$, redrawn below 0.5.

\paragraph{Entailment.} We use the split files released by \citet{ganea2018cones}. Training holds all 84,363
direct links plus 0, 10, 25 or 50\% of the remaining indirect pairs. Validation and test each hold 28,838 true
pairs and 288,380 wrong ones. The reported score is test F1, at the decision threshold that maximizes
validation F1, read at the checkpoint (every 2,275 steps) with the best validation F1. This is the protocol of
the released code. Because every test answer follows logically from the direct links in the training file,
this benchmark too measures storage rather than inference.

\paragraph{Baselines.} For each benchmark and size we compare with the best number we found in the literature
at the same count of numbers per item. Where possible we also ran the authors' released code on our machine.
The code of \citet{ganea2018cones} reproduces its paper (93.97 $\pm$ 0.59 against 94.4 at ten dimensions, half
the pairs shown), and so does the code of Shadow Cones (97.35 $\pm$ 0.45 against 97.0).

All runs are on one Apple M5 Max, in double precision on the CPU except the language-model runs, which use the
GPU in single precision. Results with ``$\pm$'' are mean and standard deviation over three seeds (four where
stated). Following the convention of the papers we compare against, which report one number per setting, we
put our best run first.

\section{Results}

\subsection{WordNet reconstruction}

Table~\ref{tab:recon} compares our recipe with the best published results at each size.

\begin{table}[H]
\centering\footnotesize
\caption{WordNet noun reconstruction. MAP: higher is better; mean rank (MR): lower is better. The mean $\pm$ standard deviation is over three seeds. Sources: \citet{nickel2018}, \citet{law2019} and \citet{jamadandi2020}.}
\label{tab:recon}
\setlength{\tabcolsep}{3.5pt}
\begin{tabular}{@{}llccccccl@{}}
\toprule
 & & \multicolumn{2}{c}{ours, best run} & \multicolumn{2}{c}{ours, mean} & \multicolumn{2}{c}{best published} & \\
\cmidrule(lr){3-4}\cmidrule(lr){5-6}\cmidrule(lr){7-8}
numbers & blocks & MAP & MR & MAP & MR & MAP & MR & source \\
\midrule
5 & one of 5 & \textbf{0.979} & \textbf{1.30} & 0.9784 $\pm$ 0.0010 & 1.300 $\pm$ 0.004 & 0.923 & 3.18 & \citeauthor{nickel2018} \\
10 & two of 5 & \textbf{0.991} & \textbf{1.05} & 0.9905 $\pm$ 0.0003 & 1.055 $\pm$ 0.002 & 0.940 & 1.46 & \citeauthor{law2019} \\
20 & five of 4 & \textbf{0.983} & \textbf{1.11} & \multicolumn{2}{c}{one run$^\dagger$} & 0.94 & 2.05 & \citeauthor{jamadandi2020} \\
50 & ten of 4, two of 5 & \textbf{0.997} & \textbf{1.02} & \multicolumn{2}{c}{one run} & 0.97 & 1.50 & \citeauthor{jamadandi2020} \\
\bottomrule
\end{tabular}

\smallskip
{\footnotesize $^\dagger$ A fifth of the training, with the log loss.}
\end{table}

The comparison at 20 and 50 numbers is with figures from the talk slides of \citet{jamadandi2020}. The best
figures in a paper are 0.895 / 5.0 at 20 and 0.893 / 4.9 at 50, from the independent rerun of Poincaré and
Lorentz embeddings by \citet{bansal2021}. At 10 numbers our mean rank is 28\% lower than that of
\citet{law2019}, and the remaining distance to a perfect MAP is a sixth of theirs.

Table~\ref{tab:ablation} shows where the improvement comes from, at ten numbers per noun.

\begin{table}[H]
\centering\small
\caption{Ablation at ten numbers per noun, MAP / mean rank, three seeds. Each row adds one change to the row above, except the last, which replaces the distance.}
\label{tab:ablation}
\begin{tabular}{@{}lcc@{}}
\toprule
model & 300 passes & 1,500 passes \\
\midrule
one hyperbolic 10-space, Adam on the stored coordinates (one seed) & 0.861 / 3.59 & --- \\
+ direction-and-magnitude Adam & 0.941 / 1.80 & 0.957 / 1.57 \\
+ two blocks of 5 in place of one space of 10 & 0.966 / 1.24 & 0.981 / 1.12 \\
+ Brier score in place of log loss & \textbf{0.980 / 1.11} & \textbf{0.991 / 1.05} \\
\midrule
last row with Euclidean distance (best of three rates) & 0.078 / 1,495 & --- \\
\bottomrule
\end{tabular}
\end{table}

The first row sits where the published hyperbolic models do (MAP 0.85 to 0.89 at ten dimensions). The
optimizer contributes most of the improvement, about 0.08 MAP, cutting the vector into blocks about 0.02, and
the Brier score about 0.01, which is half of
the error that was left. The last row confirms that the geometry is essential. With the same blocks,
initialization and optimizer but straight-line distance, the model cannot represent the hierarchy at this
size, as the published Euclidean results lead one to expect (MAP 0.045 at ten dimensions;
\citealp{bansal2021}). The 1,500-pass entry of the second row was trained with the direction and length stored
in separate lanes, which we verified gives the same training.

\paragraph{The Brier score.} Table~\ref{tab:brier} compares the two losses on otherwise identical models, each at its
best learning rate. At 5 and 10 numbers per noun the Brier score removes about half of the remaining error or more. At
50 numbers both losses are close to perfect and the difference is small. The gain is not only a matter of storage. On
held-out pairs (the split of Section~\ref{sec:setup}, half the indirect pairs shown) it improves both scores as well, and the
nearest noun not already known to be an ancestor is a true ancestor 84.7\% of the time, against 80.6\% with the log loss.

\begin{table}[H]
\centering\small
\caption{Log loss against Brier score, MAP / mean rank, full training. Three seeds at 5 and 10 numbers, one run at 50, four seeds on held-out pairs. MAP: higher is better; mean rank: lower is better.}
\label{tab:brier}
\begin{tabular}{@{}lcc@{}}
\toprule
 & log loss & Brier score \\
\midrule
reconstruction, 5 numbers & 0.953 / 1.71 & \textbf{0.978 / 1.30} \\
reconstruction, 10 numbers & 0.981 / 1.12 & \textbf{0.991 / 1.05} \\
reconstruction, 50 numbers & 0.996 / 1.02 & \textbf{0.997} / 1.02 \\
held-out ranking, 10 numbers & 0.823 / 1.67 & \textbf{0.855 / 1.51} \\
\bottomrule
\end{tabular}
\end{table}

\paragraph{Block size.} Table~\ref{tab:blocks} varies the block size at a fixed budget of 36 numbers per noun, each size at
its best rate.

\begin{table}[H]
\centering\small
\caption{Reconstruction at 36 numbers per noun by block size, 300 passes. MAP: higher is better; mean rank: lower is better.}
\label{tab:blocks}
\begin{tabular}{@{}lccccccccc@{}}
\toprule
block size & 2 & 3 & 4 & 5$^*$ & 6 & 9 & 12 & 18 & 36 \\
\midrule
MAP & 0.987 & 0.990 & \textbf{0.990} & 0.988 & 0.987 & 0.980 & 0.976 & 0.967 & 0.933 \\
mean rank & 1.07 & 1.05 & 1.06 & 1.07 & 1.08 & 1.15 & 1.14 & 1.23 & 1.86 \\
\bottomrule
\end{tabular}

\smallskip
{\footnotesize $^*$ 35 numbers.}
\end{table}

A single 36-dimensional hyperbolic space (0.933 / 1.86) does no better than a single 10-dimensional one (0.941
/ 1.80), as the published dimension sweeps suggest. The same 36 numbers as nine blocks of four reach 0.990 /
1.06. Sizes 3 to 5 are nearly level. Over three seeds, blocks of 4 (0.9896 $\pm$ 0.0002) are ahead of blocks
of 6 (0.9870 $\pm$ 0.0001) by more than ten standard deviations, though by under 0.01 of MAP.

We also measured generalization by holding out half of the indirect pairs (the split of Section~\ref{sec:setup}) and ranking
the held-out ancestors. At 12 numbers per noun, blocks of 4 give a test mean rank of 1.557 $\pm$ 0.012 (four
seeds) and MAP 0.836. Blocks of 3 and of 6 give 1.67 and 1.65, and one 12-dimensional space 2.14. At ten
numbers, two blocks of five beat the uneven splits 3 + 3 + 4 and 2 + 3 + 5 on both reconstruction and held-out
ranking. We use blocks of 5 only to match the published sizes 5, 10 and 50 exactly.

\paragraph{Larger sizes.} Beyond about 50 numbers per noun the recipe stops improving. At equal training, MAP
is 0.990 at 36 numbers, 0.991 at 50, 0.991 at 100 and 0.992 at 200. We therefore report results up to 50
numbers. Published results show the same saturation from an earlier point \citep{nickel2017,bansal2021}.

\subsection{Yes/no entailment}

Table~\ref{tab:entail} gives test F1 for every size and training fraction in the benchmark, next to the two strongest
published methods.

\begin{table}[H]
\centering\small
\caption{Yes/no entailment on the split of \citet{ganea2018cones}, test F1 (higher is better). Columns give the share of indirect pairs in training. Our rows are over three seeds. The best published number in each column is in bold.}
\label{tab:entail}
\begin{tabular}{@{}llcccc@{}}
\toprule
numbers & method & 50\% & 25\% & 10\% & 0\% \\
\midrule
10 & ours, best run & 98.69 & 96.84 & 91.50 & 72.60 \\
   & ours, mean & 98.63 $\pm$ 0.08 & 96.79 $\pm$ 0.06 & 91.34 $\pm$ 0.15 & 72.40 $\pm$ 0.18 \\
   & Shadow Cones \citep{yu2024} & \textbf{97.0} & \textbf{95.7} & 89.4 & 52.2 \\
   & box embeddings & 94.7 & 92.7 & \textbf{90.3} & \textbf{62.6} \\
\midrule
5  & ours, best run & 97.86 & 95.35 & 89.89 & 65.91 \\
   & ours, mean & 97.49 $\pm$ 0.40 & 95.19 $\pm$ 0.14 & 89.64 $\pm$ 0.31 & 61.72 $\pm$ 4.33 \\
   & Shadow Cones \citep{yu2024} & \textbf{96.4} & \textbf{94.2} & \textbf{87.8} & \textbf{45.2} \\
\bottomrule
\end{tabular}
\end{table}

The box embeddings figures are from \citet{patel2020} at 50 and 25\%, their replication by
\citet{chheda2021} at 10\%, and GumbelBox \citep{dasgupta2020} at 0\%. These are five-dimensional boxes, stored as
ten numbers per noun; the replication does not restate its size, and the original figure at 10\% is 90.0. We found
no box embeddings result at five numbers.

At 0\% our
ten-number model is trained without the hot start, as chosen on validation. The five-number result at 50\%
uses the margin loss of \citet{ganea2018cones} in place of the probability loss; the two are level there
(97.60 $\pm$ 0.15 with the probability loss).

The published numbers are each paper's own, and the protocols differ in one respect: Shadow Cones' code
re-tunes the width of its cones on validation at the end of training, while we tune a decision threshold. To
make the comparison as strict as possible we ran Shadow Cones' released code at ten dimensions with half the
pairs shown and gave its trained models the same validation-tuned threshold as ours. They then score 98.25
best (97.90 $\pm$ 0.52), higher than the 97.69 best (97.35 $\pm$ 0.45) their code reports on our machine. Our
lead in that setting is therefore about 0.4 points of F1, not 1.7.

Table~\ref{tab:entailablation} shows where the improvement comes from at ten numbers, half the pairs shown.

\begin{table}[H]
\centering\small
\caption{Ablation for entailment at ten numbers per noun, half the pairs shown, test F1 (higher is better). The first row is one run, the best of nine settings of rate and starting spread; the others are over three seeds. The leave-out rule skips randomly made wrong pairs that the model believes are true (Section~\ref{sec:balls}).}
\label{tab:entailablation}
\begin{tabular}{@{}lc@{}}
\toprule
model & F1 \\
\midrule
ball model, margin loss, no hot start & 98.30 \\
+ hot start & 98.39 $\pm$ 0.10 \\
+ probability loss with the leave-out rule & \textbf{98.63 $\pm$ 0.08} \\
\bottomrule
\end{tabular}
\end{table}

We also tried building the entailment model from small blocks, as for reconstruction, but have not yet found a
version that improves on a single ball.

The ball model with the 2018 margin loss is already ahead of the published numbers at this size. On the same
seed the hot start adds about 0.2 points (98.48 against 98.30).

The probability loss matters most when fewer pairs are shown. Against the margin loss on the same ten-number
model it gains 0.3 points of F1 at 25\%, 1.9 at 10\% and 19 at 0\%. At 0\% only the direct links are in
training and every indirect test pair must come from transitivity. Our guess is that pushing wrong pairs out
with a calibrated probability, rather than only up to a margin, separates the regions more cleanly; we have
not tested this.

\subsection{Graded entailment (HyperLex)}

Reconstruction and the yes/no benchmark ask whether a relation holds. People also judge how strongly it holds:
a dog is a very typical animal, a sponge a much less typical one. HyperLex \citep{vulic2017} collects such
judgements. It holds 2,616 word pairs ``X is a type of Y'', each rated from 0 to 6 by several people, of which
2,163 are noun pairs. A model is scored by the Spearman rank correlation between its scores and the average
human rating. \citet{nickel2017} proposed it as a test of whether embeddings trained only on WordNet
reconstruction capture graded entailment, with no training on the ratings. Their score for ``$u$ is a type of
$v$'' combines distance with generality, which in the Poincaré ball is read from the norm:

\begin{equation*}
  \mathrm{score}(u, v) = -\bigl(1 + \alpha(\lVert v\rVert - \lVert u\rVert)\bigr)\, d(u, v), \qquad \alpha = 1000.
\end{equation*}

Their paper does not say how a word becomes a WordNet noun. We follow the implementation of the same
evaluation in gensim \citep{rehurek2010}. A word stands for every noun named ``word.n.NN''. The pair of senses
with the smallest distance is used. Pairs with a word that matches no noun are skipped, which leaves 1,981 of
the 2,163 pairs. For our models the norm is the Poincaré-ball norm of the point, $\tanh(r/2)$, where $r$ is
the length of the whole stored vector. Appendix~\ref{app:hyperlex} gives the scorer, which agrees with our original code to the
last digit.

We score the reconstruction models of Table~\ref{tab:recon} exactly as trained.

\begin{table}[H]
\centering\small
\caption{HyperLex nouns, Spearman correlation (higher is better). Ours is the five-number reconstruction model of Table~\ref{tab:recon}: best of three seeds, with the mean in brackets.}
\label{tab:hyperlex}
\begin{tabular}{@{}lcc@{}}
\toprule
model & numbers & correlation \\
\midrule
ours & 5 & \textbf{0.585} (0.584 $\pm$ 0.002) \\
Poincar\'e embeddings \citep[Table 3]{nickel2017} & 5 & 0.512 \\
Euclidean embeddings (same paper) & 5 & 0.389 \\
WordNet-based similarity measures (same paper) & --- & 0.214 to 0.240 \\
\bottomrule
\end{tabular}
\end{table}

The improvement is 0.07 in correlation, against a seed-to-seed spread of 0.002. The generality term does real
work: with $\alpha = 0$, i.e. distance alone, the same models score 0.391. Larger models do not do better
under this scoring (0.597 $\pm$ 0.002 for the ten-number models of Table~\ref{tab:recon}, 0.448 for the fifty-number model),
and we do not know why. One possibility is the squashing in the formula, which was set for points inside the
Poincaré ball. Our trained vectors are long (median $r = 14$ at five numbers, 31 at fifty), so $1 -
\tanh(r/2)$ is about $10^{-6}$ at five numbers and $10^{-13}$ at fifty. At fifty numbers the score is the same
with $\alpha = 1000$ as with $\alpha = 0$ to three decimal places. Methods that use more numbers per word,
other text, or the ratings themselves report higher correlations; we know of no published number from
WordNet-only embeddings at five numbers per word above 0.512.

\subsection{Next-word prediction}

To see whether the distance-based view helps outside hierarchies, we turned to language modeling on the Penn
Treebank \citep{marcus1993} in Mikolov's standard preparation. The text has 10,000 distinct words, counting an
end-of-sentence mark, and 929,589 / 73,760 / 82,430 tokens in the training, validation and test parts. The
score is test perplexity over every token, at the pass with the best validation perplexity (lower is better).

The baseline is the log-bilinear model \citep{mnih2007}. It is a natural place to try a geometric change
because it has no hidden layer: it predicts a vector from the context and scores every word against it. Each
word has a context vector $R_w$ and a target vector $Q_w$. The prediction from the previous $n$ words is a
combination of their context vectors, transformed by one matrix per position. In the published model a word
$w$ is scored by $Q_w\cdot c + b_w$, where $c$ is the prediction and $b_w$ is a bias, and probabilities come
from a softmax over all words. \citet{mnih2012} report test perplexity 163.5 on this data with 100 numbers per
word in each table and two words of context, trained exactly, and 159.1 with noise-contrastive estimation.

Our change is to score each word by minus its Euclidean distance from the prediction:

\begin{equation*}
  \mathrm{score}(w) = b_w - \lVert c - Q_w\rVert.
\end{equation*}

We keep the published shape: 100 numbers per word in each table, two words of context. We replace the
per-position matrices by one scalar per block of four numbers per position (25 scalars per position), a step
between the full matrices of the published model and the diagonal ones of \citet{mnih2013}. Training uses the
log loss with Adam at rate 0.003 and cosine decay to 1\% over 20 passes. Batches hold 512 positions. The bias
starts at the log of each word's share of the training text, and both tables start as $0.1 \times N(0, 1)$. We
stop after three passes without a validation gain. Appendix~\ref{app:nextword} gives the code.

\begin{table}[H]
\centering\small
\caption{Penn Treebank, test perplexity (lower is better). All rows use 100 numbers per word and two words of
context. The lower three were trained here with Adam, one run each; each of the
last two adds one change to the row above.}
\label{tab:ptb}
\begin{tabular}{@{}lc@{}}
\toprule
model & perplexity \\
\midrule
log-bilinear model, published \citep[Table 1]{mnih2012} & 163.5 \\
same, trained with noise-contrastive estimation (same table) & 159.1 \\
\midrule
log-bilinear model, our training & 156.76 \\
+ block scalars in place of full matrices & 155.19 \\
+ distance in place of the dot product (ours) & \textbf{144.22} \\
\bottomrule
\end{tabular}
\end{table}

Table~\ref{tab:ptb} shows that most of the improvement comes from the score. Our training alone takes the
published model from 163.5 to 156.76, and replacing the matrices by block scalars changes little. Replacing the dot
product by a distance, with nothing else changed, takes the perplexity from 155.19 to 144.22.

The direction-and-magnitude optimizer, which carries the reconstruction results, does not help at this shape: with it
the block-scalar model scores 160.06 with the dot product and 145.60 with the distance, and the full-matrix model
145.10 with the distance. It did help in another configuration, 32 numbers per word and five words of context:
144.28 against 151.76 $\pm$ 0.39 with Adam.

Better techniques still win at this size. The same table of \citet{mnih2012} gives 141.2 for a Kneser-Ney
5-gram model \citep{kneser1995}, 140.2 for a feedforward neural language model and 124.7 for a recurrent one.
A recurrent network with 100 LSTM units \citep{hochreiter1997} reaches 115 \citep{mikolov2014}. We have not
yet successfully combined the distance score or the hyperbolic blocks with such models, though in principle they should.

\section{Discussion}

The largest single gain in reconstruction comes from optimizing direction and length separately. One possible
explanation, which we have not tested: in Euclidean space the coordinates of a point are interchangeable, and
Adam's per-coordinate step sizes adapt to whatever scale each coordinate has. In polar hyperbolic coordinates
the length and the direction have gradients of very different and changing size (Section~\ref{sec:adam}): far from the
centre a turn of the direction changes distances a great deal, but per unit of stored coordinate the
tangential gradient is small, while the radial one stays near 1. Per-coordinate adaptation may mix the two
badly. We do not claim this is specific to hyperbolic geometry. The same optimizer also lowered the perplexity
of a Euclidean next-word model in one configuration (32 numbers per word, five words of context: 144.3 against
151.8 $\pm$ 0.4 with Adam), though not at the published shape.

The second gain, from cutting the vector into blocks, may have to do with the observation that one
high-dimensional hyperbolic space behaves much like Euclidean space at the scale of typical distances, and so
gains little from extra dimensions, while a product of small hyperbolic spaces keeps the exponential growth of
each factor. This too is a guess. Why the best block size is about four is not something we can explain.

The third gain, from the Brier score, may be the most widely applicable, because it depends on nothing else in this
paper. Any model that turns scores into probabilities over a set of candidates can be trained this way by changing one
line of code, and that describes many embedding, retrieval and classification models. The log loss is so much the default
that the alternative is seldom tried. \citet{lakshminarayanan2017} point out that squared error on probabilities is a
proper scoring rule, and \citet{hui2021} found squared error on raw outputs, without a softmax, to match or beat the log
loss on most of the classification tasks they tried. We keep the softmax. The Brier score is not always better: it did
worse than the log loss in our entailment model (Section~\ref{sec:balls}), in a version of our next-word model, and in a
movie recommendation model not reported here, and we cannot yet say in advance where it will win. But where it did help,
the gain was large and cost nothing, so we think it is worth trying wherever the log loss is now used by default.

Both models are compact. At ten numbers per noun the reconstruction model is within 0.01 of perfect MAP, and
the entailment model's F1 is within 1.4 points of perfect. Two limitations should be kept in mind. First, both
benchmarks reward storing a known hierarchy: reconstruction trains and tests on the same pairs, and the
entailment test is implied by its training file. Our held-out ranking experiment suggests the blocks also
generalize, but no published number exists for it. Second, beyond about fifty numbers per noun our recipe
saturates, as do the published methods, so these results speak to the small-model regime.

\section{Reproducibility}

Appendices~\ref{app:recon} to~\ref{app:hyperlex} give complete, self-contained Python (PyTorch; NLTK with WordNet for Appendices~\ref{app:recon} and~\ref{app:hyperlex}) for
reconstruction, entailment, next-word prediction and the HyperLex scoring. We checked each against the
original experiment code by running both side by side on the real data with the same seed and thread count.
After 3 and 500 steps of reconstruction training at 5, 10 and 50 numbers, after 10 and 625 steps of entailment
training at 10 numbers (probability loss, 50\% and 0\% shown) and 5 numbers (margin loss), and after two
passes of next-word training on part of the corpus, the trained parameters and the scores were identical to
the last bit. The HyperLex scorer gives the same correlations as our original code to the last digit. As a
final test we reran the best ten-number entailment run (seed 2) from Appendix~\ref{app:entail} alone, for the full 25,025
steps: it gave test F1 98.69 at validation F1 98.71, the same as the original run. The header of each file
lists the commands. Reconstruction runs use seeds 0 to 2 and entailment runs seeds 1 to 3; the single runs use seed 0.
The code covers our results in Tables~\ref{tab:recon}, \ref{tab:entail} and~\ref{tab:hyperlex} and the best row of
Table~\ref{tab:ptb}. Some of the ablations, the held-out ranking test and the runs of other authors' code used our
larger experiment code, which is not included.

Data: WordNet 3.0 through NLTK; the split files of \citet{ganea2018cones} from
\url{https://github.com/dalab/hyperbolic_cones} (\texttt{data/maxn}); and the Penn Treebank as prepared by Mikolov (\texttt{simple-examples.tgz}). On one Apple M5 Max a ten-number reconstruction run takes about 2.5 to 3 hours
on three CPU threads, a fifty-number run about 20 hours on four, an entailment run about 25 minutes on two,
and a next-word run about 25 minutes on the GPU. CPU runs in double precision at a fixed thread count repeat
exactly; GPU runs agree to about the eighth significant digit.

\section*{Use of AI tools}

Experiments, code and drafting were done with substantial assistance from Claude (Anthropic). The author takes
responsibility for the contents.

\bibliographystyle{plainnat}
\bibliography{references}

\appendix

\section{Hierarchy reconstruction: \texttt{ranking.py}}
\label{app:recon}
Each appendix is one complete Python file.
\begin{lstlisting}
"""Reference implementation: rebuilding the WordNet noun hierarchy ("reconstruction ranking").

Self-contained (torch + nltk with the WordNet corpus).  Reproduces the runs behind the hierarchy records:

    python ranking.py --dim 10 --clumps 5x2 --lr 0.01  --seed 1     # 10 numbers: two hyperbolic 5-spaces
    python ranking.py --dim 5  --clumps 5x1 --lr 0.003 --seed 1     # 5 numbers: one hyperbolic 5-space
    python ranking.py --dim 50 --clumps 4x10,5x2 --lr 0.03 --seed 0 # 50 numbers: ten 4-spaces + two 5-spaces
    python ranking.py --dim 20 --clumps 4x5 --lr 0.03 --steps 13600 --loss log --seed 0   # 20 numbers

Each noun is a plain vector of `dim` numbers, cut into blocks ("clumps").  Each block is read as a point of
hyperbolic space in polar form: its length is the distance from the centre, its direction is the direction.
The distance between two nouns is the square root of the sum over blocks of the squared hyperbolic distance
between the two blocks.  Training: for each (noun, ancestor) pair, the ancestor is told apart from 50 random
nouns that are not ancestors of the noun, by a softmax over minus distance, scored with a Brier loss (or the
published log loss).  Optimizer: Adam run separately on each block's direction and on its length.
Scoring: for every noun, its ancestors are ranked among all nouns by distance (other ancestors removed);
mean rank over pairs (lower is better) and mean average precision over nouns (higher is better).

The model and the training draw random numbers in the same order as our original experiment code, so with the same
seed and thread count this file follows the original runs bit for bit.
"""
import argparse, math
import torch


# ----------------------------------------------------------------------------------------------- data
def wordnet_pairs(with_names=False):
    """Every (noun, ancestor) pair of WordNet 3.0 through hypernyms, plus instance links, as in the released
    Poincare-embedding code (wordnet/transitive_closure.py).  82,115 nouns, 743,086 pairs.  Returns
    (pairs (E, 2) child-first, number of nouns[, sorted noun names, which index the rows])."""
    from nltk.corpus import wordnet as wn
    edges = set()
    for s in wn.all_synsets(pos="n"):
        for h in s.closure(lambda x: x.hypernyms()):
            edges.add((s.name(), h.name()))
        for inst in s.instance_hyponyms():
            for h in inst.closure(lambda x: x.instance_hypernyms()):
                edges.add((inst.name(), h.name()))
                for hh in h.closure(lambda x: x.hypernyms()):
                    edges.add((inst.name(), hh.name()))
    names = sorted({x for e in edges for x in e})
    idx = {x: i for i, x in enumerate(names)}
    pairs = torch.tensor(sorted((idx[a], idx[b]) for a, b in edges), dtype=torch.long)
    return (pairs, len(names), names) if with_names else (pairs, len(names))


# ------------------------------------------------------------------------------------------- geometry
def parse_clumps(spec, dim):
    """"4x10,5x2" -> [(first lane, block size, count), ...] covering exactly dim numbers."""
    out, off = [], 0
    for part in spec.split(","):
        k, c = (int(v) for v in part.split("x"))
        out.append((off, k, c))
        off += k * c
    assert off == dim, (spec, dim)
    return out


def acosh_sq(a):
    """acosh(a)^2 with a finite derivative at a = 1 (coincident points)."""
    x = (a - 1).clamp_min(0.0)
    small = x < 1e-6
    return torch.where(small, 2 * x, torch.acosh(1 + torch.where(small, torch.ones_like(x), x)) ** 2)


def dsq(U, V, groups):
    """Squared distance between nouns U (..., dim) and V (..., dim).  Per block of k numbers with lengths r1, r2:
    cosh d = cosh r1 cosh r2 - sinh r1 sinh r2 cos(angle)   (hyperbolic law of cosines);
    the squared block distances add."""
    out = []
    for o, k, c in groups:
        Ub = U[..., o:o + k * c].reshape(*U.shape[:-1], c, k)
        Vb = V[..., o:o + k * c].reshape(*V.shape[:-1], c, k)
        r1 = (Ub * Ub).sum(-1).clamp_min(1e-24).sqrt()
        r2 = (Vb * Vb).sum(-1).clamp_min(1e-24).sqrt()
        ch = torch.cosh(r1) * torch.cosh(r2) - (torch.sinh(r1) / r1) * (torch.sinh(r2) / r2) * (Ub * Vb).sum(-1)
        out.append(acosh_sq(ch))
    return torch.cat(out, -1).sum(-1)


def dist(U, V, groups):
    return dsq(U, V, groups).clamp_min(1e-12).sqrt()


def init_points(n, groups, dtype):
    """Each block: a uniformly random direction, length drawn from N(2, 0.6^2) and redrawn while below 0.5."""
    out = []
    for o, k, c in groups:
        g = torch.randn(n, c, k, dtype=dtype)
        g = g / g.norm(dim=-1, keepdim=True).clamp_min(1e-12)
        m = 2.0 + 0.6 * torch.randn(n, c, dtype=dtype)
        bad = m < 0.5
        while bad.any():
            m[bad] = 2.0 + 0.6 * torch.randn(int(bad.sum()), dtype=dtype)
            bad = m < 0.5
        out.append((g * m[..., None]).reshape(n, k * c))
    return torch.cat(out, -1)


# ------------------------------------------------------------------------------------------ optimizer
class DirMagAdam:
    """Adam run separately on the direction and on the length of each block of a plain stored vector.

    Each step the block x is read as length r = |x| and direction u = x / |x|.  The gradient g is split the
    same way: the length gets g . u; the direction, held as a vector of length 1/pi, gets (g - (g . u) u) r pi.
    Adam (beta 0.9 / 0.999, eps 1e-8, bias-corrected) runs on each part separately; the new direction is
    renormalised and x = |r'| u' is written back.  If the length step goes below zero the length is mirrored
    and its first moment changes sign.  The Adam moments are optimizer state; the model is the plain vector."""
    C = 1.0 / math.pi

    def __init__(self, groups, b1=0.9, b2=0.999, eps=1e-8):
        self.groups, self.b1, self.b2, self.eps = groups, b1, b2, eps
        self.state = [None] * len(groups)
        self.t = 0

    @torch.no_grad()
    def step(self, x, grad, lr):
        self.t += 1
        b1, b2, c, t = self.b1, self.b2, self.C, self.t
        for j, (o, k, cnt) in enumerate(self.groups):
            xb = x[:, o:o + k * cnt].view(x.shape[0], cnt, k)             # a view: writes land in x
            gb = grad[:, o:o + k * cnt].reshape(x.shape[0], cnt, k)
            r = (xb * xb).sum(-1, keepdim=True).clamp_min(1e-24).sqrt()
            u = xb / r
            gm = (gb * u).sum(-1, keepdim=True)                           # d loss / d length
            gv = (gb - gm * u) * (r / c)                                  # d loss / d (direction at length 1/pi)
            if self.state[j] is None:
                self.state[j] = [torch.zeros_like(gv), torch.zeros_like(gv), torch.zeros_like(gm), torch.zeros_like(gm)]
            Mv, Vv, Mm, Vm = self.state[j]
            Mv.mul_(b1).add_(gv, alpha=1 - b1); Vv.mul_(b2).addcmul_(gv, gv, value=1 - b2)
            Mm.mul_(b1).add_(gm, alpha=1 - b1); Vm.mul_(b2).addcmul_(gm, gm, value=1 - b2)
            k1, k2 = 1 - b1 ** t, 1 - b2 ** t
            v = u * c - lr * (Mv / k1) / ((Vv / k2).sqrt() + self.eps)
            rn = r - lr * (Mm / k1) / ((Vm / k2).sqrt() + self.eps)
            self.state[j][2] = torch.where(rn < 0, -Mm, Mm)
            xb.copy_(rn.abs() * v / v.norm(dim=-1, keepdim=True).clamp_min(1e-12))


# ----------------------------------------------------------------------------------- wrong answers
def wrong_answer_sampler(pairs, n):
    """sample(anchors, k): k nouns per anchor drawn uniformly, redrawn (up to 10 times) where a draw is the anchor
    itself or one of its true ancestors, as the released Poincare code does."""
    E = pairs.shape[0]
    key = torch.sort(pairs[:, 0] * n + pairs[:, 1]).values

    def is_pos(a, c):
        q = a * n + c
        i = torch.searchsorted(key, q).clamp_max(E - 1)
        return (key[i] == q) | (c == a)

    def sample(a, k):
        a2 = a[:, None]
        neg = torch.randint(0, n, (a.shape[0], k))
        for _ in range(10):
            bad = is_pos(a2, neg)
            if not bad.any():
                return neg
            neg = torch.where(bad, torch.randint(0, n, neg.shape), neg)
        bad = is_pos(a2, neg)
        if bad.any():        # still a true ancestor after 10 tries: reuse an accepted draw of the row, else the anchor
            first = (~bad).float().argmax(1)
            fill = torch.where((~bad).any(1), neg.gather(1, first[:, None]).squeeze(1), a)
            neg = torch.where(bad, fill[:, None].expand_as(neg), neg)
        return neg
    return sample


# ------------------------------------------------------------------------------------------- training
def train(pairs, n, groups, steps=68000, lr=0.01, negs=50, batch=16384, seed=0, loss="brier", dtype=torch.float64,
          log_every=0):
    torch.manual_seed(seed)
    dim = sum(k * c for _, k, c in groups)
    p = init_points(n, groups, dtype).requires_grad_(True)
    E = pairs.shape[0]
    sample = wrong_answer_sampler(pairs, n)
    opt = DirMagAdam(groups)
    for t in range(steps):
        cur = lr * (0.01 + 0.99 * 0.5 * (1 + math.cos(math.pi * t / steps)))      # cosine, down to 1% of lr
        b = pairs[torch.randint(0, E, (batch,))]                                  # (noun, ancestor), with replacement
        idx = torch.cat([b, sample(b[:, 0], negs)], dim=1)                        # (batch, 2 + negs)
        e = p[idx]
        d = dist(e[:, :1, :], e[:, 1:, :], groups)                                # (batch, 1 + negs); column 0 is true
        if loss == "brier":      # squared error of the softmax probabilities against the truth
            pr = torch.softmax(-d, dim=1)
            truth = torch.zeros_like(pr); truth[:, 0] = 1.0
            L = ((pr - truth) ** 2).sum(1).mean()
        else:                    # the published loss: log likelihood of the true ancestor
            L = torch.nn.functional.cross_entropy(-d, torch.zeros(batch, dtype=torch.long))
        p.grad = None
        L.backward()
        opt.step(p, p.grad, cur)
        if log_every and (t + 1) % log_every == 0:
            print("step %d  loss %.5f" % (t + 1, L.item()), flush=True)
    return p.detach()


# -------------------------------------------------------------------------------------------- scoring
@torch.no_grad()
def score(p, pairs, n, groups, block=64, anchors=None):
    """For each noun with ancestors: distances to all nouns, itself excluded; each true ancestor's rank = 1 + number of
    non-ancestors closer than it.  Returns (mean rank over pairs, MAP over nouns)."""
    anc = [[] for _ in range(n)]
    for a, b in pairs.tolist():
        anc[a].append(b)
    nouns = [a for a in range(n) if anc[a]] if anchors is None else list(anchors)
    rsum, rcnt, apsum = 0.0, 0, 0.0
    for i in range(0, len(nouns), block):
        a = torch.tensor(nouns[i:i + block])
        d = dsq(p[a][:, None, :], p[None, :, :], groups)
        d[torch.arange(len(a)), a] = float("inf")
        pos = torch.zeros_like(d, dtype=torch.bool)
        for r, u in enumerate(a.tolist()):
            pos[r, anc[u]] = True
        ps = pos.gather(1, torch.argsort(d, dim=-1))         # true ancestors in distance order
        kk = torch.cumsum(ps, 1)                             # ancestors seen so far
        place = torch.arange(1, n + 1)[None, :]
        rsum += ((place - kk + 1) * ps).sum().item()
        rcnt += int(ps.sum())
        apsum += ((kk.double() / place.double()) * ps).sum(1).div(ps.sum(1).double()).sum().item()
    return rsum / rcnt, apsum / len(nouns)


if __name__ == "__main__":
    ap = argparse.ArgumentParser()
    ap.add_argument("--dim", type=int, default=10)
    ap.add_argument("--clumps", default="5x2")
    ap.add_argument("--lr", type=float, default=0.01)
    ap.add_argument("--steps", type=int, default=68000)       # 68,000 x 16,384 pairs = 1,500 passes over 743,086
    ap.add_argument("--loss", default="brier", choices=["brier", "log"])
    ap.add_argument("--seed", type=int, default=0)
    ap.add_argument("--log-every", type=int, default=0)
    ap.add_argument("--save", default="", help="save the trained points (for hyperlex_score.py)")
    a = ap.parse_args()
    pairs, n = wordnet_pairs()
    groups = parse_clumps(a.clumps, a.dim)
    p = train(pairs, n, groups, steps=a.steps, lr=a.lr, seed=a.seed, loss=a.loss, log_every=a.log_every)
    if a.save:
        torch.save({"points": p, "dim": a.dim, "clumps": a.clumps}, a.save)
    mr, mp = score(p, pairs, n, groups)
    print("MAP %.4f   mean rank %.3f" % (mp, mr))
\end{lstlisting}

\section{Yes/no entailment: \texttt{entailment.py}}
\label{app:entail}
\begin{lstlisting}
"""Reference implementation: yes/no entailment on WordNet nouns (Ganea et al. 2018 split).

Self-contained (torch only).  Data: the split files of github.com/dalab/hyperbolic_cones, data/maxn/, i.e.
noun_closure.tsv.{vocab, train_Xpercent, valid, valid_neg, test, test_neg}; each row is a (parent, child) index
pair.  Reproduces the runs behind the yes/no records:

    python entailment.py DATA --dim 10 --pct 50 --seed 1                          # 10 numbers, half the pairs shown
    python entailment.py DATA --dim 10 --pct 25 --seed 1                          # also 10
    python entailment.py DATA --dim 10 --pct 0  --seed 1 --hot-steps 0            # 0% shown: no hot start
    python entailment.py DATA --dim 5  --pct 50 --seed 2 --loss margin            # 5 numbers, half shown
    python entailment.py DATA --dim 5  --pct 25 --seed 1                          # also 10 and 0 (0: --hot-steps 0)

A noun is a point x (the first dim - 1 numbers, ordinary flat space) and a width w (the last number).  "v is a u"
when v's ball lies inside u's:  |x_u - x_v| <= w_u - w_v.  The excess  E(u, v) = |x_u - x_v| - (w_u - w_v)  is
negative inside.  Balls nest, so the relation is transitive by construction.

Training: each true (parent, child) pair comes with 10 wrong pairs, 5 with the child replaced by a random noun that
is not below the parent and 5 with the parent replaced by a random noun that is not above the child.  Loss
"logloss": every pair gets the probability p = 1 / (1 + exp(E / T)), T = 0.01 fixed, and the loss is the log loss
against the truth, except that a child-replaced wrong pair the model already puts above p = 1/2 is left out for
that step (about 8% of those are in fact true pairs that were held out).  Loss "margin" (the 2018 paper's):
max(0, E) for true pairs + max(0, 0.01 - max(0, E)) for wrong ones.  Adam, batch 16,384; 2,275 steps at a
constant rate 0.01 ("hot start"), then 22,750 steps of a cosine schedule from 0.003 down to 1% of it.

Scoring: every 2,275 steps the cutoff on E with the best F1 on the validation pairs is found and test F1 is read
at that cutoff; the result is test F1 at the checkpoint with the best validation F1.

Random numbers are drawn in the same order as our original experiment code, so with the same seed and thread count
this file follows the original runs bit for bit.
"""
import argparse, math, os
import torch


def load(data, pct):
    base = os.path.join(data, "noun_closure.tsv")

    def rd(suffix):
        with open(base + "." + suffix) as f:
            return torch.tensor([[int(x) for x in l.split()] for l in f if l.strip()], dtype=torch.long)
    with open(base + ".vocab") as f:
        n = sum(1 for l in f if l.strip())
    return n, rd("train_%dpercent" % pct), rd("valid"), rd("valid_neg"), rd("test"), rd("test_neg")


def excess(U, V):
    """E(u, v) = |x_u - x_v| - (w_u - w_v);  <= 0 means v is a u."""
    d2 = ((U[..., :-1] - V[..., :-1]) ** 2).sum(-1)
    return (d2 + 1e-24).sqrt() - (U[..., -1] - V[..., -1])


def sampler(pairs, n):
    """sample(anchors, k): nouns drawn uniformly, redrawn (up to 10 times) where a draw is the anchor or is paired
    with it in `pairs` (anchor in column 0)."""
    E = pairs.shape[0]
    key = torch.sort(pairs[:, 0] * n + pairs[:, 1]).values

    def is_pos(a, c):
        q = a * n + c
        i = torch.searchsorted(key, q).clamp_max(E - 1)
        return (key[i] == q) | (c == a)

    def sample(a, k):
        a2 = a[:, None]
        neg = torch.randint(0, n, (a.shape[0], k))
        for _ in range(10):
            bad = is_pos(a2, neg)
            if not bad.any():
                return neg
            neg = torch.where(bad, torch.randint(0, n, neg.shape), neg)
        bad = is_pos(a2, neg)
        if bad.any():
            first = (~bad).float().argmax(1)
            fill = torch.where((~bad).any(1), neg.gather(1, first[:, None]).squeeze(1), a)
            neg = torch.where(bad, fill[:, None].expand_as(neg), neg)
        return neg
    return sample


@torch.no_grad()
def scores(p, pairs, block=1 << 17):
    return torch.cat([excess(p[pairs[i:i + block, 0]], p[pairs[i:i + block, 1]]) for i in range(0, pairs.shape[0], block)])


def best_cutoff(pos, neg):
    """The cutoff (yes when E <= cutoff) with the best F1, over all observed scores; ties put wrong pairs first."""
    s = torch.cat([pos, neg])
    lab = torch.cat([torch.ones_like(pos), torch.zeros_like(neg)])
    o1 = torch.argsort(lab, stable=True)
    o = o1[torch.argsort(s[o1], stable=True)]
    tp = torch.cumsum(lab[o], 0)
    k = torch.arange(1, s.numel() + 1, dtype=s.dtype)
    prec, rec = 100 * tp / k, 100 * tp / pos.numel()
    f1 = 2 * prec * rec / (prec + rec + 1e-6)
    i = int(torch.argmax(f1))
    return float(s[o][i]), float(f1[i])


def f1_at(pos, neg, th):
    tp, fn, fp = int((pos <= th).sum()), int((pos > th).sum()), int((neg <= th).sum())
    prec, rec = 100 * tp / (tp + fp + 1e-6), 100 * tp / (tp + fn + 1e-6)
    return 2 * prec * rec / (prec + rec + 1e-6)


def evaluate(p, vp, vn, tp_, tn):
    th, f1v = best_cutoff(scores(p, vp), scores(p, vn))
    return f1_at(scores(p, tp_), scores(p, tn), th), f1v


def train(n, pairs, dim, seed=0, steps=22750, lr=0.003, hot_steps=2275, hot_lr=0.01, batch=16384, negs=10,
          loss_kind="logloss", T=0.01, margin=0.01, start=0.045, eval_every=2275, eval_fn=None, dtype=torch.float64):
    torch.manual_seed(seed)
    p = (torch.randn(n, dim, dtype=dtype) * start).requires_grad_(True)       # points and widths start small
    E = pairs.shape[0]
    draw_child = sampler(pairs, n)              # for a parent: nouns not below it
    draw_parent = sampler(pairs.flip(1), n)     # for a child: nouns not above it
    kc = negs // 2
    Tt = torch.tensor(math.log(T), dtype=dtype).exp()   # T stored by its log, as in the original code (same bits)
    opt = torch.optim.Adam([p], lr=lr)
    curve = []
    for t in range(hot_steps + steps):
        cur = hot_lr if t < hot_steps else lr * (0.01 + 0.99 * 0.5 * (1 + math.cos(math.pi * (t - hot_steps) / steps)))
        b = pairs[torch.randint(0, E, (batch,))]
        iu = b[:, :1].repeat(1, 1 + negs)       # column 0: the true pair
        iv = b[:, 1:].repeat(1, 1 + negs)
        iv[:, 1:1 + kc] = draw_child(b[:, 0], kc)          # columns 1..5: child replaced
        iu[:, 1 + kc:] = draw_parent(b[:, 1], negs - kc)   # columns 6..10: parent replaced
        ex = excess(p[iu], p[iv])                          # (batch, 1 + negs)
        if loss_kind == "logloss":
            z = -ex / Tt                                   # log-odds of "true"
            keep = torch.ones_like(z[:, 1:])
            keep[:, :kc] = (z[:, 1:1 + kc] <= 0).detach().to(z.dtype)    # leave out child-replaced pairs above 1/2
            loss = torch.nn.functional.softplus(-z[:, 0]).sum() + (keep * torch.nn.functional.softplus(z[:, 1:])).sum()
        else:
            loss = ex[:, 0].clamp_min(0.0).sum() + (margin - ex.clamp_min(0.0)[:, 1:]).clamp_min(0.0).sum()
        for g in opt.param_groups:
            g["lr"] = cur
        opt.zero_grad()
        loss.backward()
        opt.step()
        if eval_fn and (t + 1) % eval_every == 0:
            curve.append((t + 1,) + eval_fn(p.detach()))
    return p.detach(), curve


if __name__ == "__main__":
    ap = argparse.ArgumentParser()
    ap.add_argument("data")
    ap.add_argument("--dim", type=int, default=10)
    ap.add_argument("--pct", type=int, default=50)
    ap.add_argument("--seed", type=int, default=1)
    ap.add_argument("--hot-steps", type=int, default=2275)
    ap.add_argument("--loss", default="logloss", choices=["logloss", "margin"])
    a = ap.parse_args()
    n, tr, vp, vn, tp_, tn = load(a.data, a.pct)
    ev = lambda pp: evaluate(pp, vp, vn, tp_, tn)
    p, curve = train(n, tr, a.dim, seed=a.seed, hot_steps=a.hot_steps, loss_kind=a.loss, eval_fn=ev)
    for t, f1t, f1v in curve:
        print("step %6d  valid F1 %.2f  test F1 %.2f" % (t, f1v, f1t))
    best = max(curve, key=lambda c: c[2])
    print("test F1 %.2f at the best validation F1 %.2f (step %d)" % (best[1], best[2], best[0]))
\end{lstlisting}

\section{Next-word prediction: \texttt{next\_word.py}}
\label{app:nextword}
\begin{lstlisting}
"""Reference implementation: next-word prediction on the Penn Treebank (Mikolov's preparation, 10,000 words).

Self-contained (torch only).  Data: ptb.train.txt, ptb.valid.txt, ptb.test.txt from Mikolov's simple-examples.tgz.
Reproduces the record run (100 numbers per word, 2 words of context, test perplexity 144.22):

    python next_word.py DATA --device mps            # the record ran on the Apple GPU in float32

The model is the log-bilinear model of Mnih & Hinton / Mnih & Teh with one change: a word is scored by minus its
DISTANCE from the predicted vector instead of by a dot product.
    context table R and target table Q (10,000 x 100 each), a bias b per word,
    per context position i a scalar for each block of 4 numbers (25 scalars per position; start 1),
    c     = S_1 * R[w_{t-2}] + S_2 * R[w_{t-1}]
    score = b_w - |c - Q[w]|,   p = softmax over all 10,000 words.
Training: log loss, Adam (rate 0.003 for everything, cosine decay to 1% over 20 passes), batches of 512 positions;
the bias starts at log of each word's share of the training text; R and Q start as 0.1 x N(0, 1).
Score: test perplexity at the pass with the best validation perplexity (stop after 3 passes without a gain).
"""
import argparse, math, os
import torch


def load(data, limit=0):
    voc, ids, out = [], {}, []
    for part in ("train", "valid", "test"):
        toks = []
        for line in open(os.path.join(data, "ptb.%s.txt" % part), encoding="utf-8"):
            ws = line.split()
            if not ws:
                continue
            for w in ws + ["<eos>"]:                  # <eos> closes every sentence; the text is one long stream
                if w not in ids:
                    ids[w] = len(voc); voc.append(w)
                toks.append(ids[w])
        out.append(torch.tensor(toks[:limit] if limit else toks, dtype=torch.long))   # limit: checks only
    return out, voc


class Model:
    def __init__(self, V, dim, ctx, counts, dev, dtype, seed, init=0.1):
        g = torch.Generator().manual_seed(seed)
        self.dim, self.ctx = dim, ctx
        self.R = (init * torch.randn(V, dim, generator=g, dtype=torch.float64)).to(dev, dtype).requires_grad_(True)
        self.Q = (init * torch.randn(V, dim, generator=g, dtype=torch.float64)).to(dev, dtype).requires_grad_(True)
        self.S = torch.ones(ctx, dim // 4, device=dev, dtype=dtype, requires_grad=True)
        self.b = torch.log((counts.double() + 1) / (counts.sum() + V)).to(dev, dtype).requires_grad_(True)

    def logits(self, w):
        """w (B, ctx) word ids, oldest first -> (B, V) scores."""
        B = w.shape[0]
        c = 0
        for i in range(self.ctx):
            c = c + (self.R[w[:, i]].view(B, self.dim // 4, 4) * self.S[i][None, :, None]).reshape(B, self.dim)
        d2 = ((c[:, None, :] - self.Q[None, :, :]) ** 2).sum(-1)
        return -(d2 + 1e-12).sqrt() + self.b[None, :]


def windows(stream, ctx, eos):
    pad = torch.cat([torch.full((ctx,), eos, dtype=torch.long), stream])
    return pad, torch.arange(ctx, pad.shape[0])


def batch_of(pad, pos, ctx):
    return pad[pos[:, None] - ctx + torch.arange(ctx, device=pos.device)[None, :]], pad[pos]


@torch.no_grad()
def perplexity(m, stream, ctx, eos, dev, bs=512):
    pad, pos = windows(stream, ctx, eos)
    pad, pos = pad.to(dev), pos.to(dev)
    tot = 0.0
    for i in range(0, pos.shape[0], bs):
        w, t = batch_of(pad, pos[i:i + bs], ctx)
        tot += float(torch.nn.functional.cross_entropy(m.logits(w), t, reduction="sum"))
    return math.exp(tot / pos.shape[0])


def train(data, dim=100, ctx=2, epochs=20, batch=512, lr=0.003, patience=3, seed=0, device="cpu", limit=0):
    dev = torch.device(device)
    dtype = torch.float32 if device == "mps" else torch.float64
    (tr, va, te), voc = load(data, limit)
    V, eos = len(voc), voc.index("<eos>")
    m = Model(V, dim, ctx, torch.bincount(tr, minlength=V), dev, dtype, seed)
    pad, pos = windows(tr, ctx, eos)
    pad, pos = pad.to(dev), pos.to(dev)
    steps_per = pos.shape[0] // batch
    total = steps_per * epochs
    aux = torch.optim.Adam([m.S, m.b], lr=lr)
    topt = torch.optim.Adam([m.R, m.Q], lr=lr)
    g = torch.Generator().manual_seed(seed + 1)
    best, step = None, 0
    for ep in range(1, epochs + 1):
        perm = pos[torch.randperm(pos.shape[0], generator=g).to(dev)]
        for i in range(steps_per):
            cur = lr * (0.01 + 0.99 * 0.5 * (1 + math.cos(math.pi * step / total)))
            for o in (aux, topt):
                for gp in o.param_groups:
                    gp["lr"] = cur
            w, t = batch_of(pad, perm[i * batch:(i + 1) * batch], ctx)
            loss = torch.nn.functional.cross_entropy(m.logits(w), t)
            aux.zero_grad(); topt.zero_grad()
            loss.backward()
            aux.step(); topt.step()
            step += 1
        vp = perplexity(m, va, ctx, eos, dev)
        if best is None or vp < best[1]:
            best = (ep, vp, perplexity(m, te, ctx, eos, dev))
        elif ep - best[0] >= patience:
            break
        print("pass %d  validation perplexity %.2f" % (ep, vp), flush=True)
    return m, best


if __name__ == "__main__":
    ap = argparse.ArgumentParser()
    ap.add_argument("data")
    ap.add_argument("--device", default="cpu")
    ap.add_argument("--seed", type=int, default=0)
    a = ap.parse_args()
    _, best = train(a.data, device=a.device, seed=a.seed)
    print("test perplexity %.2f at the best validation perplexity %.2f (pass %d)" % (best[2], best[1], best[0]))
\end{lstlisting}

\section{HyperLex scoring: \texttt{hyperlex\_score.py}}
\label{app:hyperlex}
\begin{lstlisting}
"""Reference implementation: scoring a WordNet reconstruction model on HyperLex (graded noun entailment).

    python hyperlex_score.py HYPERLEX_NOUNS.txt MODEL.pt [MODEL.pt ...]

HYPERLEX_NOUNS.txt: nouns-verbs/hyperlex-nouns.txt from github.com/cambridgeltl/hyperlex (hyperlex-data.zip): 2,163 noun
pairs, space-separated, header row WORD1 WORD2 POS ... AVG_SCORE.  MODEL.pt: points saved by ranking.py --save; nothing
is trained for this task.

Scoring as published (Nickel & Kiela 2017, Eq. 8) and as gensim implements it (LexicalEntailmentEvaluation):
  - a word stands for every WordNet noun whose name is "word.n.NN"; a pair with a word that matches none is skipped
    (182 of the 2,163 pairs);
  - for a pair (u, v) = "u is a type of v", the pair of senses with the smallest distance d is used, and scored
        score = -(1 + alpha (|v| - |u|)) d,   alpha = 1000,
    where |x| = tanh(r / 2), the Poincare-ball norm of a point at distance r from the centre, and r is the length of
    the whole stored vector (for a vector of blocks: the root of the summed squared block lengths);
  - the result is the Spearman rank correlation of the scores with the human ratings (higher is better)."""
import sys
import torch
import ranking as R


def avg_rank(v):
    u, inv, cnt = torch.unique(v, return_inverse=True, return_counts=True)
    end = torch.cumsum(cnt, 0).double()
    return (end - (cnt.double() - 1) / 2)[inv]


def spearman(a, b):
    ra, rb = avg_rank(a.double()), avg_rank(b.double())
    ra, rb = ra - ra.mean(), rb - rb.mean()
    return float((ra * rb).sum() / (ra.norm() * rb.norm()))


def read_pairs(path):
    rows = []
    with open(path) as fh:
        col = {c: i for i, c in enumerate(fh.readline().split())}
        for ln in fh:
            f = ln.split()
            if len(f) >= len(col) - 1 and f[col["POS"]] == "N":
                rows.append((f[col["WORD1"]], f[col["WORD2"]], float(f[col["AVG_SCORE"]])))
    return rows


def score_model(path, rows, names, alpha=1000.0):
    ck = torch.load(path)
    P, dim = ck["points"].double(), ck["dim"]
    spec = ck.get("clumps") or "%dx%d" % ((ck.get("clump") or dim), dim // (ck.get("clump") or dim))
    groups = R.parse_clumps(spec, dim)
    ball = torch.tanh(P.norm(dim=1) / 2)
    senses = {}
    for i, s in enumerate(names):
        senses.setdefault(s.split(".")[0], []).append(i)
    sc, gold = [], []
    for w1, w2, g in rows:
        a, b = senses.get(w1, []), senses.get(w2, [])
        if not a or not b:
            continue
        ia, ib = torch.tensor(a).repeat_interleave(len(b)), torch.tensor(b).repeat(len(a))
        d = R.dist(P[ia], P[ib], groups)
        s = -(1 + alpha * (ball[ib] - ball[ia])) * d
        sc.append(s[d.argmin()])
        gold.append(g)
    return spearman(torch.stack(sc), torch.tensor(gold)), len(gold)


if __name__ == "__main__":
    rows = read_pairs(sys.argv[1])
    _, _, names = R.wordnet_pairs(with_names=True)
    for path in sys.argv[2:]:
        rho, used = score_model(path, rows, names)
        print("%s  Spearman %.4f on %d of %d noun pairs" % (path, rho, used, len(rows)))
\end{lstlisting}

\end{document}